# Accurate but Not Always Reliable: Auditing Calibration and Interpretability of Federated Gastrointestinal Endoscopy Classifiers under Client Heterogeneity

Muhammad Danial Ahmad Qureshi[1], Yasir Mahmood[2*], Syed Farooq Ali[1], Ehtesham ul Haq Dar[1]

[1]Department of Artificial Intelligence, University of Management and Technology, Lahore, Punjab, Pakistan

[2]Department of Computer Science and Software Engineering, College of Computing and Artificial Intelligence, United Arab Emirates University (UAEU), P.O. Box 15551, Al Ain, United Arab Emirates

[*]Corresponding author: yasir.mahmood@uaeu.ac.ae

# Abstract

Federated learning lets hospitals train gastrointestinal (GI) endoscopy classifiers without pooling images, and such models are routinely reported as both accurate and well-calibrated. We show that this reassurance is conditional: the standard evaluation, on identically distributed (IID) clients, overstates how reliable these models remain once clients differ, as they do in any real multi-institutional setting. Using a combined Kvasir set of 4,000 images across eight classes, we benchmark ten models under a single Federated Averaging protocol and audit the strongest, a fine-tuned federated ConvNeXt-Tiny, not only for accuracy but for calibration and explanation faithfulness. Under balanced IID clients the framework is trustworthy on every axis: it reaches 94.17% accuracy and a 0.996 macro AUC at an expected calibration error (ECE) of 0.007; a controlled comparison shows federated-IID training is statistically indistinguishable from centralized training (McNemar, not significant); and Grad-CAM, LIME, and SHAP agree that predictions rest on clinically meaningful mucosal and lesion regions. Under a realistic non-IID partition, however, reliability degrades faster than headline accuracy implies: for the same backbone, accuracy falls to 84.0% while ECE rises roughly four-fold (0.014 to 0.063), so the model becomes not merely less accurate but overconfident—precisely the failure that undermines its intended use as a triage-ready second reader. We argue that calibration and interpretability, measured under heterogeneity rather than assumed from IID splits, should be reporting standards for federated clinical imaging.

# 1 Introduction

Cancer of the digestive tract is one of the most deadly cancers worldwide, and most of these cancers can be treated successfully if diagnosed early, but not if diagnosed late (Hellmann et al. 2025; Wadhwa et al. 2022; Săftoiu et al. 2020). The early catch is made possible by endoscopy: the clinician sees the mucosa and makes his decision at the moment. But the ability to read those images well is not a uniform skill. Two endoscopists can disagree on the same frame and one endoscopist can miss a finding early in a long list but pick it up later (Mascarenhas 2021; Jha et al. 2021). However, often times the picture isn't the issue, a minor lesion may lie in a fold, and normal tissue may look worse than it is under strange lighting. All of these affect accuracy and can lead to disagreement, even among experienced readers (Ali et al. 2021; Bernal et al. 2017; Ali 2022; Cao et al. 2024; Stidham et al. 2019). Figure S1 translates the stakes into figures: colorectal, stomach, liver, oesophageal and pancreatic cancers are responsible for millions of new cases and deaths each year.

Some of that variability can be removed from the loop with deep learning. Convolutional networks are very effective at handling GI tasks like detecting polyps and grading diseases without the need to handcraft features, which was a common approach for older systems (Du et al. 2019; Sumiyama et al. 2020; Alagappan et al. 2018; Min, Kwak, and Cha 2019; Pang, Zhao, and Weng 2021). A deep polyp detector reduced the adenoma miss rate compared to high-definition white-light colonoscopy (Brown et al. 2022; Nazarian et al. 2021; Larsen et al. 2022). This progress was made possible by public benchmarks: Kvasir provided the community with a labelled, multi-class endoscopic set for reproducible studies, and HyperKvasir extended it with much more images and video (Pogorelov et al. 2017; Borgli et al. 2020; Jha et al. 2020). The vast majority of this is based on one assumption, which is seldom explicitly mentioned: that the images required for training can be collected in a centralized location. In reality, they can't. It's important that patient records are transferred between clinics and hospitals, and that a hospital's endoscopy archive remains in the hospital, for good reason. The solution to this is federated learning, which trains on the data at each site and only sends the model weights to a central server which combines them, with no image ever leaving the owner's institution. The most common approach is Federated Averaging (FedAvg) (McMahan et al. 2017). Recent surveys agree that when data cannot be pooled FedAvg is the natural answer, but they are candid about what still goes wrong: client heterogeneity, communication cost, and the lack of an agreed evaluation protocol (Teo et al. 2024; Guan et al. 2024). That's no footnote in the field of GI endoscopy, where the scope, the hospital, and the patient can all alter the appearance of the image.

Backbone is important, as well. The first deep networks that became trainable were residual connections (He et al. 2016) and then designs continued to push accuracy and efficiency further. ConvNeXt is a pure convolutional network at its core, while also incorporating some concepts from vision transformers, whereas the Swin transformer uses attention to window features across multiple scales, but shifted windows as inputs (Liu et al. 2021). It is not something that can be determined on paper which of these is the best for federated GI classification, it must be determined by testing them against each other. The last thing that can be overlooked is the need to keep things simple. A model to be placed beside a clinician should be readable and verifiable by a clinician who is already familiar with the model. We use three tools: Grad-CAM identifies the areas that support a prediction (Selvaraju et al. 2017), LIME measures the contribution of a single decision by modifying superpixels in the local neighbourhood (Ribeiro, Singh, and Guestrin 2016), and SHAP quantifies the contribution of each region with a fair share of the credit in an additive scheme (Lundberg and Lee 2017). When read side by side, they indicate if the network is focusing on mucosa and lesions, or on background and artefacts.

## 1.1 Problem statement and contributions

The development of the classification of GI endoscopy has outpaced the evaluation of it. The few federated studies report the accuracy on identically-distributed clients, a setting where Federated Averaging is close to centralized training by construction, and thus a favorable setting for Federated Averaging. Two properties of a clinical decision-support tool that are almost never studied together are: the model's confidence is calibrated; and that calibration, along with the regions the model cares about, is robust to the client heterogeneity that is guaranteed in practice. This study does not only focus on accuracy, but also on reliability. Its contributions are:

• A reliability audit of federated eight-class GI endoscopy classification on a combined Kvasir dataset, where ten models are trained using one FedAvg protocol and the best performing model, a fine-tuned federated ConvNeXt-Tiny, is assessed for both accuracy and calibration and explanation faithfulness.

• A calibration and agreement analysis (expected calibration error, reliability diagrams, bootstrap confidence intervals, Cohen's $\kappa$ and Matthews correlation coefficient) that conveys the confidence quality instead of just reporting bare point estimates.

A controlled decentralization study (centralized vs federated-IID vs federated non-IID) that demonstrates that federation appears free on both accuracy and calibration when the data is IID, but the calibration degrades at a rate proportional to accuracy when the data is not IID, causing the model to become overconfident exactly when it needs to be underconfident.

A multi-method interpretability analysis (Grad-CAM, LIME, SHAP) was performed to assess the consistency of the model's focus on clinically relevant tissue in the same conditions, with the feature-space structure of t-SNE and UMAP.

The contribution is thus not a new record of accuracy, but a demonstration that the trustworthiness of a federated GI classifier is conditional: it works well and is well characterized when clients are balanced, but is measurably fragile when clients are not balanced, as seen when evaluating the accuracy of the classifier, but not when it is assumed. And it is not a record of accuracy that comes at the cost of a hospital giving up control of its images.

# 2 Related Work

One of the reasons for this interest in computer-aided endoscopy is that the reading is difficult and varies depending on imaging setup, appearance of the lesions, the anatomy and who ever is holding the scope. The classification, detection and segmentation in inflammation, polyps and procedural views are now performed using new deep learning algorithms. It is more difficult to trust a clinician that output. After all, it is all about labelled data, privacy-sensitive training, and explanations of the model decision.

Most of the things that have been reproduced go back to Kvasir. It was compiled early by Pogorelov et al. (Pogorelov et al. 2017) and all anatomical landmarks and pathological findings as well as the states of intervention were labeled, which was quickly adopted as reference set for the multi-class GI classification. Two follow-ups were made to the bottom. HyperKvasir (Borgli et al. 2020) is much larger and combines labelled and unlabelled material, Kvasir-SEG (Jha et al. 2020) provides polyp segmentation masks. All three are the same: public data that can be "annotated" by experts and then rerun by another group.

Those information formed an extended series of classification papers.Ahmed et al. (Ahmed et al. 2023) proposed hybrid models using Kvasir and obtained the improvement of transfer learning with feature fusion in terms of precision and recall. Similarly, Gunasekaran et al. (Gunasekaran et al. 2023) went with the ensemble approach as GIT-Net and argued that the combination of multiple backbones provided an additional level of robustness on Kvasir-v2. Yoshioka et al. (Yoshioka et al. 2023) focused on the challenging oesophagitis-versus-z-line call and combined it with explainability. All of the above, very well done. It has one weakness, however, as the training is centralized and all images stored in a single repository, both of which can be ruled out by privacy rules.

Federated learning is the way around that. A proposal for this is FedAvg introduced by McMahan et al. (McMahan et al. 2017), which work fine in medical imaging since hospitals are no place to give away their data. Both the literature and the survey itself is encouraging, but not naive. Both Teo et al. (Teo et al. 2024) and Guan et al. (Guan et al. 2024) argue for the need of privacy-preserving collaboration and share the same grievances: the heterogeneity of data, communication overhead, and the varying nature of clients and evaluation (no standardization). The heterogeneity is no foot note in GI endoscopy. The images may be quite different if the device, hospital or patient is changed. That is the axis our robustness study places a number to, not simply taking it for granted.

On the modelling side the lineage is well known. He et al. (He et al. 2016) demonstrated the trainability of deep networks with Residual Connections, the Convolutional recipe got an update by ConvNeXt (Liu et al. 2022), and the Swin transformer (Liu et al. 2021) is learning the representation from shifted window attention across scales. Once they're on one federated footing, as we do, “which backbone is better here” evolves from an opinion to an evidence. There's a toolkit of its own for interpretability. All of these methods provide a view into the same decision, and each of them provides insight into whether the model's attention is focused on the tissue or on the background. What "nobody has yet put together" and what we did here is a pipeline connecting these threads: federated training, a fair fight between backbones, performance reported with calibration and significance, not just a single number, a non-IID stress test, actually run, and interpretability checked three ways.

# 3 Materials and Methods

## 3.1 Study design

The pipeline is operated in six phases. We preprocess and prepare the data, partition it by stratified sampling, carve it into federated clients, train with FedAvg, and then interpret the result of the training, i.e., what the model learned. Figure 1 draws the ConvNeXt-Tiny backbone together with the federated loop; Figure S2 then follows the whole thing end to end, from collecting the images through to evaluation and explainability.

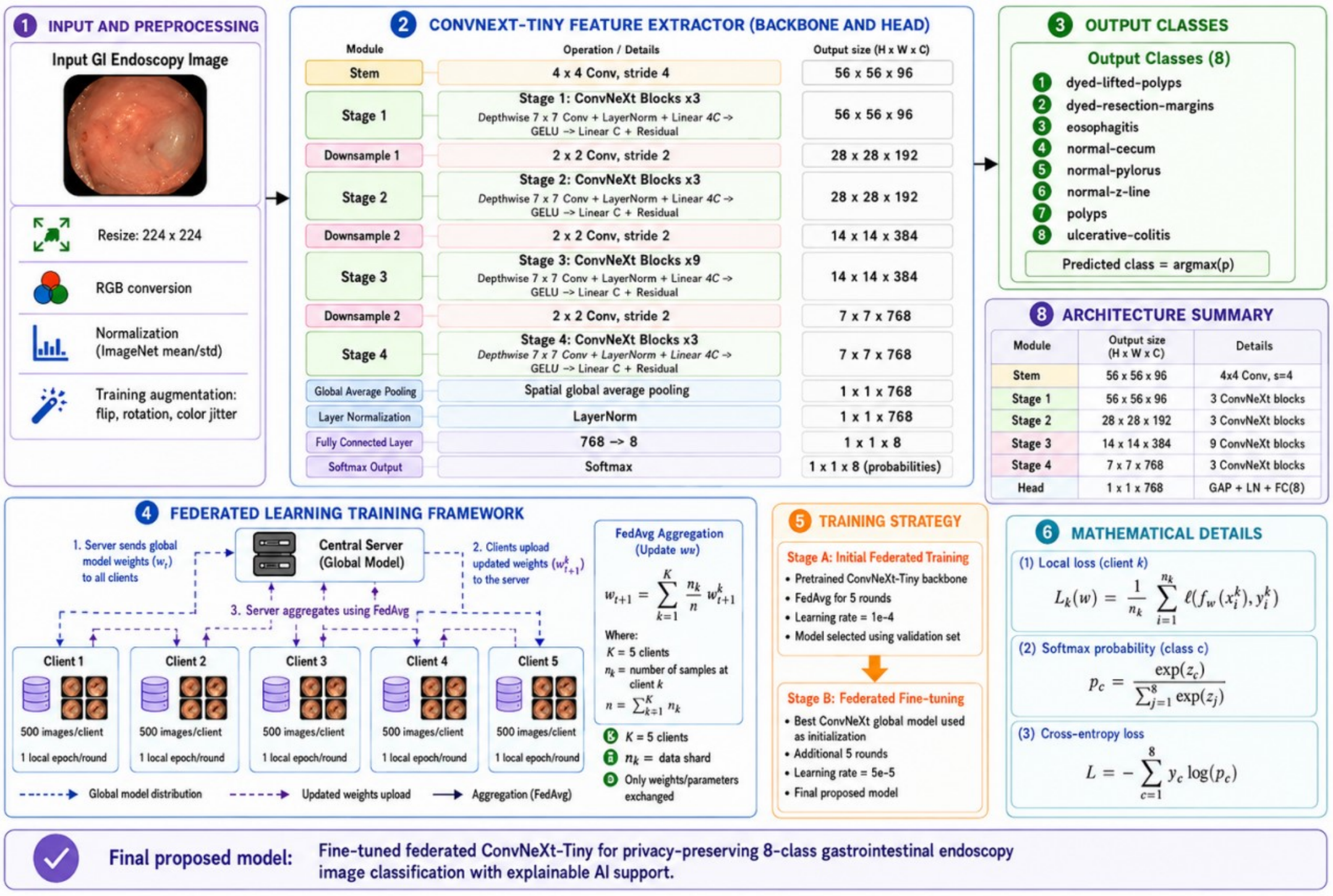

*Figure 1. Proposed framework: input preprocessing, the ConvNeXt-Tiny backbone and classification head, the eight output classes, the five-client FedAvg training loop, and the two stage strategy that produces the fine-tuned federated ConvNeXt-Tiny model.*

## 3.2 Dataset

Our data is a single set stitched together from Kvasir-v1 and Kvasir-v2, 2,000 images from each, for 4,000 RGB frames in total. Eight categories are represented: dyed-lifted-polyps, dyed-resection-margins, esophagitis, normal-cecum, normal-pylorus, normal-z-line, polyps, and ulcerative-colitis. Before anything else we went through the frames for readability and threw out anything corrupted, so nothing broken made it into the final set. Figure 2 shows a representative frame from each class, and Figure S3 lays out the composition, the class balance, the split, and how the images were handed to the clients. Write the full dataset as

$$\mathrm{D}=\{(x_i,y_i)\}_{i=1}^{N},$$

where $x_i$ is the $i$-th image, $y_i \in \{1,2,\ldots,C\}$ its label, $N=4000$, and $C=8$.

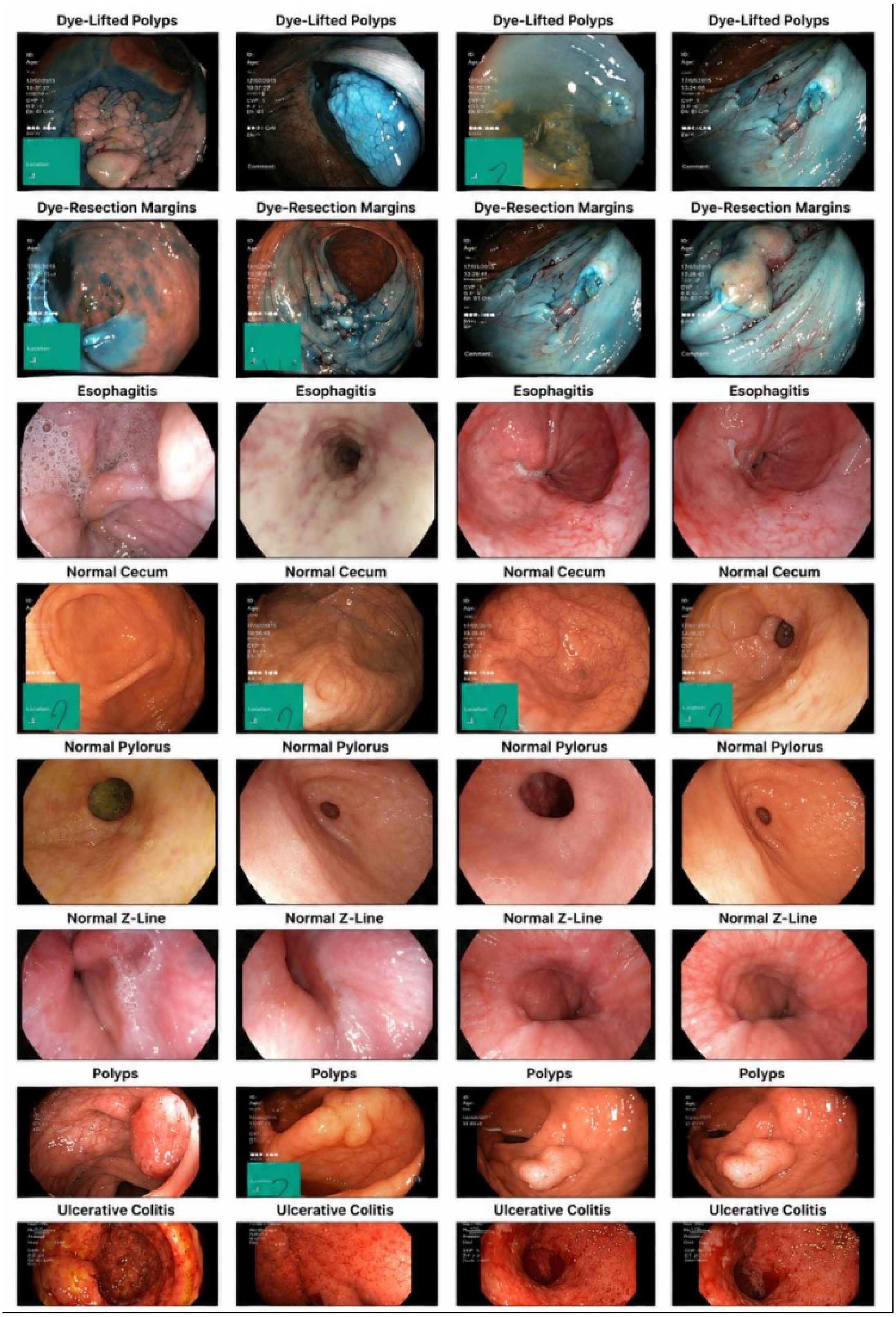

Dye-Lifted Polyps
ID:
Age:
Location:
Dye-Lifted Polyps
ID:
Age:
Comment:
Dye-Lifted Polyps
ID:
Age:
Dye-Lifted Polyps
ID:
Age:
Comment:
Dye-Resection Margins
ID:
Age:
Location:
Dye-Resection Margins
ID:
Age:
Dye-Resection Margins
ID:
Age:
Comment:
Dye-Resection Margins
ID:
Age:
Comment:
Esophagitis
Esophagitis
Esophagitis
Esophagitis
Normal Cecum
ID:
Age:
Location:
Normal Cecum
ID:
Age:
Location:
Normal Cecum
ID:
Age:
Location:
Normal Cecum
ID:
Age:
Location:
Normal Pylorus
Normal Pylorus
Normal Pylorus
Normal Pylorus
Normal Z-Line
Normal Z-Line
Normal Z-Line
Normal Z-Line
Polyps
Polyps
Polyps
Polyps
Ulcerative Colitis
Ulcerative Colitis
Ulcerative Colitis
Ulcerative Colitis

***Figure 2.*** *Example frames from the combined Kvasir set, with one row standing in for each of the eight gastrointestinal categories.*

### 3.3 Preprocessing and augmentation

Each frame was scaled to $224 \times 224$ to match the input size of the convolutional and transformer backbones, converted to RGB and normalized using standard imageNet statistics. Per channel for an input image x that normalization is

$$\hat{x}_c = \frac{x_c - \mu_c}{\sigma_c},$$

where $c$ indexes the RGB channel, with $\mu=[0.485,0.456,0.406]$ and $\sigma=[0.229,0.224,0.225]$. During training we used random horizontal flipping, random rotation, and mild colour jitter; validation and test images were only resized and normalized, with no augmentation.

### 3.4 Train–validation–test partitioning

The full dataset was split into training, validation, and test subsets by stratified sampling, which preserves the class distribution across subsets. We used a 70 / 15 / 15 split, giving 2,800 training, 600 validation, and 600 test images. The test set was held out completely and was never used during training, aggregation, model selection, or fine-tuning:

$$\mathrm{D} = \mathrm{D}_{\text{train}} \cup \mathrm{D}_{\text{val}} \cup \mathrm{D}_{\text{test}}, \quad \mathrm{D}_{\text{train}} \cap \mathrm{D}_{\text{val}} \cap \mathrm{D}_{\text{test}} = \varnothing.$$

### 3.5 Federated client construction

To simulate a multi-institutional environment, the training set was divided into five client datasets of 560 images each. The main experiments use an IID stratified partition, so each client holds a balanced representation of the eight categories:

$$\mathrm{D}_{\text{train}} = \bigcup_{k=1}^{K} \mathrm{D}_k, \quad \mathrm{D}_i \cap \mathrm{D}_j = \varnothing,\ i \neq j,$$

with $K=5$. Each client trained on its own data only; raw images were never shared with the server, and only model parameters were exchanged during aggregation. The client-wise class distribution is given in Table S1. Section 4.6 relaxes the IID assumption and repartitions the same training data with a non-IID label skew.

## 3.6 Federated learning formulation

Federated learning trained the models in a decentralized manner, each client optimizing a local objective on its own data. The local empirical risk for client $k$ was

$$L_k(w)=\frac{1}{n_k}\sum_{i=1}^{n_k} \ell\left(f_w(x_i^k),y_i^k\right),$$

where $w$ are the model parameters, $n_k$ the number of local samples, and $\ell(\cdot)$ the loss. The global objective was

$$\min_w L(w)=\sum_{k=1}^{K}\frac{n_k}{n}L_k(w),$$

with $n=\sum_{k=1}^{K} n_k$. At each round $t$ the server broadcast the current global parameters $w_t$; every client trained locally for one epoch and returned $w_{t+1}^k$, which the server aggregated by Federated Averaging:

$$w_{t+1}=\sum_{k=1}^{K}\frac{n_k}{n}\, w_{t+1}^k.$$

In the IID setup every client held the same number of samples, so $n_k/n=1/K$ and the weighted sum reduces to a simple mean:

$$w_{t+1}=\frac{1}{K}\sum_{k=1}^{K} w_{t+1}^k.$$

This averaging identity is worth noting, because it makes precise the sense in which the balanced federated setup is a controlled, centralized-equivalent baseline; Section 4.6 tests what happens when that balance is broken.

## 3.7 Loss function and optimization

Models were trained with categorical cross-entropy. For a sample with true label $y_i$ and predicted probability $\hat{p}_{i,c}$ for class $c$,

$$\ell(y_i, \hat{p}_i) = -\sum_{c=1}^{C} y_{i,c} \, \log(\hat{p}_{i,c}),$$

with class probabilities from the softmax

$$\hat{p}_{i,c} = \frac{\exp(z_{i,c})}{\sum_{j=1}^{C} \exp(z_{i,j})}.$$

All models used AdamW at an initial learning rate of $1 \times 10^{-4}$ and weight decay of $1 \times 10^{-4}$, with batch size 32. Each client ran one local epoch per round, and initial training lasted five federated rounds. The best ConvNeXt-Tiny model was then fine-tuned for five additional rounds at a reduced learning rate of $5 \times 10^{-5}$.

## 3.8 Models evaluated

Several architectures were trained under the same federated protocol: a custom CNN, MobileNetV2 (Sandler et al. 2018), EfficientNet-B0 (Tan and Le 2019), ResNet50 (He et al. 2016), DenseNet121 (Huang et al. 2017), ConvNeXt-Tiny (Liu et al. 2022), and Swin-Tiny (Liu et al. 2021), along with late-fusion and weighted-fusion ensembles. The custom CNN was a shallow network trained from scratch with no pretrained weights, included to gauge how much a compact model learns without transfer learning. The remaining backbones were adapted for eight-class classification by replacing their final layer with a task-specific output of dimension $C=8$. For an input $x_i$ each model produced logits $z_i=f_w(x_i)$, $z_i \in \mathbb{R}^8$, and the predicted class was

$$\hat{y}_i = \arg\max_{c \in \{1,\ldots,C\}} \hat{p}_{i,c}.$$

## 3.9 Proposed fine-tuned federated ConvNeXt-Tiny

The proposed model is a fine-tuned federated ConvNeXt-Tiny. It couples a ConvNeXt-Tiny feature extractor with global pooling and a fully connected head for eight-class prediction. Formally, $\mathrm{h}_i=\phi_\theta(x_i)$, where $\phi_\theta$ is the backbone and $\mathrm{h}_i$ the embedding, and the logits are $z_i=W\mathrm{h}_i+b$. The model first underwent the same five-round federated protocol as the others; the best global ConvNeXt-Tiny then served as the starting point for a further five rounds at a lower learning rate. The selected final model was validated on the basis of its performance and tested once on the held-out test set. The full configuration is given in Table S2 for reproducibility. The backbone is based on the ConvNeXt-Tiny design: 4×4 stride-4 “patchify” stem, 4 sets of ConvNeXt blocks and global average pooling followed by the classification head.

## 3.10 Late-fusion and weighted-fusion models

Beyond single-model training, we tested whether combining complementary predictions helped. The fusion models combined the logits of ConvNeXt-Tiny, Swin-Tiny, and ResNet50. For equal late fusion the fused logits were $z_i^{\text{fusion}}=\frac{1}{M}\sum_{m=1}^{M} z_i^{(m)}$ with $M=3$; for weighted fusion $z_i^{\text{fusion}}=\sum_{m=1}^{M} \alpha_m z_i^{(m)}$ with $\sum_m \alpha_m=1$. The weighted configuration used weights of 0.60, 0.25, and 0.15 for ConvNeXt-Tiny, Swin-Tiny, and ResNet50. Final probabilities came from a softmax over the fused logits.

### 3.11 Evaluation metrics

Performance was measured with accuracy, precision, recall, the F1-score, the confusion matrix, and multiclass ROC-AUC, all computed on the held-out test set:

$$\text{Accuracy}=\frac{TP+TN}{TP+TN+FP+FN},$$

$$\text{Precision}=\frac{TP}{TP+FP}, \quad \text{Recall}=\frac{TP}{TP+FN},$$

$$\text{F1}=2\times\frac{\text{Precision}\times\text{Recall}}{\text{Precision}+\text{Recall}}.$$

For multiclass evaluation we used weighted averages to account for class support, and the macro one-vs-rest ROC-AUC

$$\text{AUC}_{\text{macro}}=\frac{1}{C}\sum_{c=1}^{C}\text{AUC}_c,$$

which weights every class equally. Because the eight classes are close to balanced, the macro average is a fair single-number summary of per-class discriminative ability.

### 3.12 Statistical analysis and calibration

To overcome point estimates, we estimated uncertainty and reliability on the 600 image test set. The 95% confidence intervals used bootstrap resampling with 2,000 bootstrap samples (Efron and Tibshirani 1993). The Cohen's kappa (Cohen 1960) and Matthews correlation coefficient (MCC) (Matthews 1975) were used to measure chance-corrected agreement. The per-image predictions were compared using paired model comparisons based on McNemar's test (McNemar 1947). Reliability was assessed with the expected calibration error (ECE), computed over 15 confidence bins as $\text{ECE}=\sum_b \frac{n_b}{N}\,|\text{acc}(b)-\text{conf}(b)|$, following standard practice for neural-network calibration (Guo et al. 2017).

### 3.13 Federated robustness protocol

The main experiments broadcast the same images to the clients. To quantify the cost of decentralization and the behaviour under heterogeneity of this framework, we trained the same ConvNeXt-Tiny backbone three times under one short, common protocol, with only the way data was distributed changed: centralized on a pooled training set, federated with five IID clients and federated with five non-IID clients. The non-IID partition was drawn from the Dirichlet distribution with concentration $\alpha=0.5$, which is a common approach to inject label skew into federated vision studies (Hsu, Qi, and Brown 2019). Here are three runs that are not part of the major experiment. They are trained from a new initialization, with an IID partition, for fewer rounds, and without fine-tuning, and hence have a little less accuracy than the corresponding rows in Table 1 and the fully-trained model of Section 3.9. They should be used as a like for like comparison between different clients and should not be considered an alternative to the main results of the test.

### 3.14 Explainability

Three post-hoc methods were applied to the final model. Grad-CAM computes gradients of the class score with respect to the backbone’s feature maps to produce class-discriminative localization maps (Selvaraju et al. 2017); LIME fits an interpretable surrogate around superpixel perturbations of the input (Ribeiro, Singh, and Guestrin 2016); and SHAP assigns each region a contribution within an additive framework based on Shapley values (Lundberg and Lee 2017). To view the learned representation directly, we also projected the final-layer features of the test images into two dimensions with t-SNE (Maaten and Hinton 2008) and UMAP (McInnes, Healy, and Melville 2018).

### 3.15 Reproducibility and implementation

All experiments were implemented in Python with PyTorch on a single GPU. The same train–validation–test split was used for every model, and all federated models shared the same client partitions, batch size, local-epoch setting, loss, optimizer, and evaluation protocol unless stated otherwise. Model selection relied on validation performance, and the independent test set was used only for final evaluation. Hyperparameters are listed in Table S2.

## 4 Results and Analysis

### 4.1 Comparative performance

Among all federated models, the fine-tuned federated ConvNeXt-Tiny gave the strongest overall performance. Table 1 reports comparative test results across accuracy, precision, recall, F1, and test loss. The fine-tuned model reached 94.17% accuracy, 94.25% precision, 94.17% recall, and a 94.16% F1, with the lowest test loss (0.1626). Standard federated ConvNeXt-Tiny achieved the second-best performance of 93.83% accuracy and 93.81% F1, followed by the performance of Swin-Tiny and the two fusion models; it is worth noting that the two fusion strategies did not outperform the fine-tuned ConvNeXt-Tiny model. That is, the ConvNeXt-Tiny representation learned from federated fine-tuning was more finely-tuned than that learned by late-stage ensemble fusion. As seen in figure 3, two things are clear. One is the custom CNN, which is 25-30 points lower than everything else, on all metrics, with a shallow network trained from scratch simply not being able to extract meaningful GI features from 2,800 images. The other is the amount of difference between the good models. Their relative rankings don't change much across all the different metrics, and the lesson is obvious: you get most of the accuracy from a modern backbone, and then you get the remaining fraction of a point by fine-tuning.

*Table 1. Comparative test-set performance of the ten federated models across accuracy, precision, recall, F1-score, and test loss.*

| Model | Type | Rounds | Test loss | Accuracy (%) | Precision (%) | F1 (%) |
| --- | --- | --- | --- | --- | --- | --- |
| Fine-tuned ConvNeXt-Tiny | Fine-tuned federated | 10 | 0.1626 | **94.17** | **94.25** | **94.16** |
| ConvNeXt-Tiny | Federated | 5 | 0.1862 | 93.83 | 94.13 | 93.81 |
| Weighted Fusion | Late-fusion ensemble | – | 0.1765 | 92.83 | 92.99 | 92.82 |
| Equal Fusion | Late-fusion ensemble | – | 0.1792 | 92.83 | 92.92 | 92.82 |
| Swin-Tiny | Federated | 5 | 0.1926 | 92.50 | 92.60 | 92.49 |
| ResNet50 | Federated | 5 | 0.2382 | 91.50 | 91.54 | 91.48 |
| MobileNetV2 | Federated | 5 | 0.2464 | 90.50 | 90.68 | 90.48 |
| DenseNet121 | Federated | 5 | 0.2840 | 89.83 | 90.28 | 89.79 |
| EfficientNet-B0 | Federated | 5 | 0.3961 | 87.67 | 87.97 | 87.64 |
| Custom CNN | Federated baseline | 5 | 1.0893 | 66.33 | 67.60 | 63.91 |

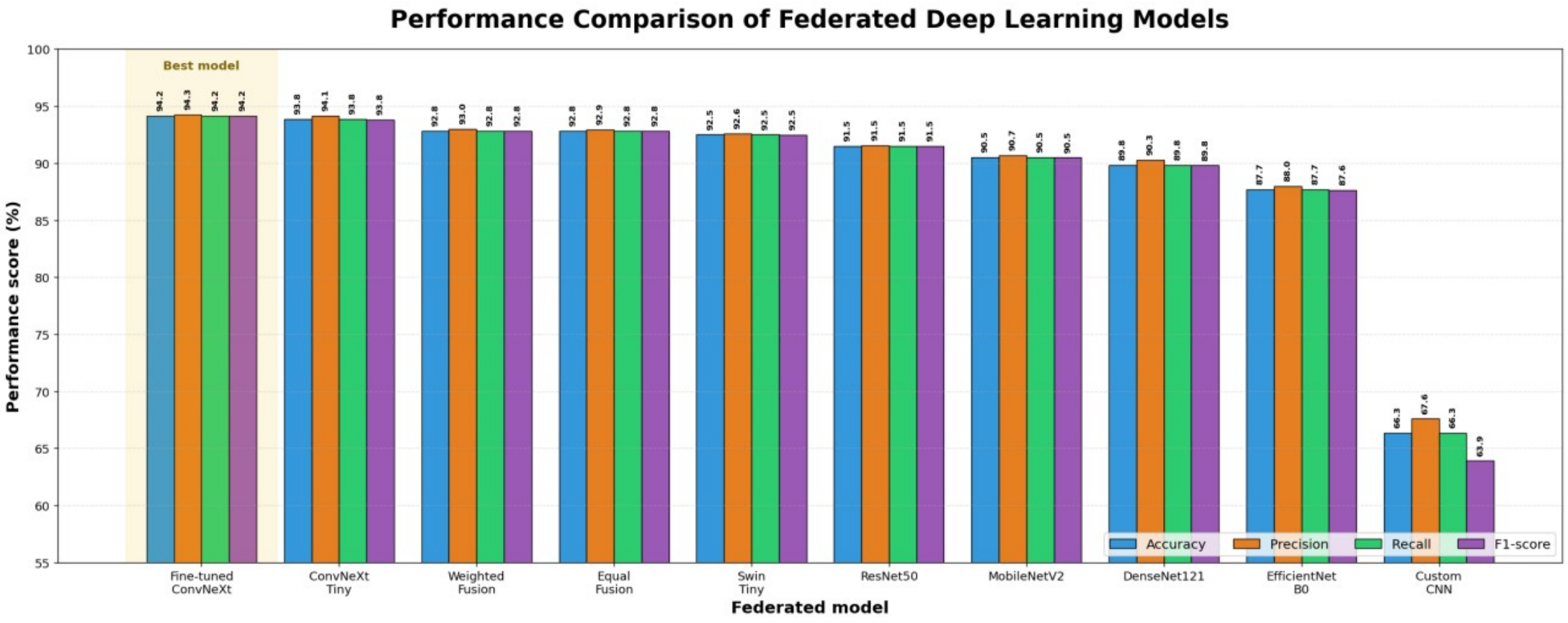

***Figure 3.*** *Performance comparison of the trained federated models across accuracy, precision, recall, and F1-score; the proposed fine-tuned ConvNeXt-Tiny is the best model on all four metrics.*

## 4.2 Per-class performance

Table 2 reports the per-class performance of the proposed model. Normal-pylorus was classified perfectly, with 100% precision, recall, and F1. Dyed-resection-margins, normal-cecum, dyed-lifted-polyps, polyps, and ulcerative-colitis all exceeded 95% F1. The two weakest classes were esophagitis (86.49% F1) and normal-z-line (87.50% F1), and this is the informative part of the table: both involve the gastro-oesophageal junction, and the errors run between them rather than scattering across unrelated categories. Esophagitis is defined by mucosal inflammation at the z-line, so a mildly inflamed z-line and a mild esophagitis can look almost identical under variable illumination, which is exactly the confusion the model makes and exactly where human readers disagree most. The confusion matrices for all models are shown in Figure S4.

***Table 2.*** *Class-wise performance of the proposed fine-tuned federated ConvNeXt-Tiny model on the independent test set, with 95% Wilson confidence intervals for recall.*

| Class | Prec. (%) | Recall (%) | Recall 95% CI | F1 (%) |
| --- | --- | --- | --- | --- |

| Class | Prec. (%) | Recall (%) | Recall 95% CI | F1 (%) |
| --- | --- | --- | --- | --- |
| dyed-lifted-polyps | 96.05 | 96.05 | [89.0, 98.6] | 96.05 |
| dyed-resection-margins | 97.22 | 95.89 | [88.6, 98.6] | 96.55 |
| esophagitis | 90.14 | 83.12 | [73.2, 89.9] | 86.49 |
| normal-cecum | 93.59 | 100.0 | [95.0, 100.0] | 96.69 |
| normal-pylorus | 100.0 | 100.0 | [95.2, 100.0] | 100.0 |
| normal-z-line | 84.34 | 90.91 | [82.4, 95.5] | 87.50 |
| polyps | 97.26 | 93.42 | [85.5, 97.2] | 95.30 |
| ulcerative-colitis | 95.77 | 94.44 | [86.6, 97.8] | 95.10 |
| Weighted average | **94.25** | **94.17** | — | **94.16** |

## 4.3 Macro ROC-AUC

Table S3 shows the macro-average ROC-AUC for each model in the one-vs-rest approach. The five models achieved a result of 0.996, and the custom CNN was the only one to fall significantly behind with 0.947. The macro ROC-AUC thus discriminates between the pretrained backbones and the from-scratch baseline, but not between the strongest models; this separation is achieved by the accuracy, F1 and test-loss results in Table 1, and by the statistical analysis below.

## 4.4 Training dynamics

The training and validation curves in Figure S5 present the performance of the models during the course of the communication rounds. The custom CNN reached early convergence and a lower validation accuracy, reflecting its limited feature extraction capabilities, while the pretrained ones quickly converged and plateaued. The additional rounds of fine-tuning did not result in a significant increase in the validation accuracy of the proposed model while the training loss continued to decrease. The good news is that this gap was precise, honing the representation without going so far as to overfit or lose what the model could generalize to.

## 4.5 Statistical analysis and calibration

A single number can make or break a test set of merely 600 images, thus we added uncertainty and reliability to the proposed model and did not only report accuracy. Bootstrapping gives an accuracy of 94.17% (95% CI 92.3–96.0) and a weighted F1 of 94.16% (92.3–96.0); Cohen’s $\kappa$ lands at 0.933 (0.912–0.954) and the Matthews correlation coefficient at 0.933. Two agreement coefficients with values around 0.93 state the same: this is far from chance, and the weighted scores are not skewed by the small class size. Organize it by class and the per-class Wilson intervals in Table 2 are similar to the confusion matrix. Recall bottoms out on esophagitis (83.1%, 95% CI 73.2–89.9) and tops out on normal-pylorus and normal-cecum, with a macro level recall of 99.2% and specificity of at least 97% for all classes.

If it is designed to counsel a clinician, not to supplant, being well calibrated is as important as being right. Because the calibration error is expected to be no more than 0.007, the accuracy of the model follows it pretty well, and is not systematically too high or too low as is evidenced in the reliability diagram in Figure 4. Its mean confidence is 95.1% on correct predictions while it is only 76.2% on its mistakes: the mistakes have clearly lower confidence and can be directed to a human reader by a simple confidence threshold. Calibration of this quality is not often mentioned for classifiers of Kvasir type and supports the concept of using Kvasir as a second reader instead of an independent reader.

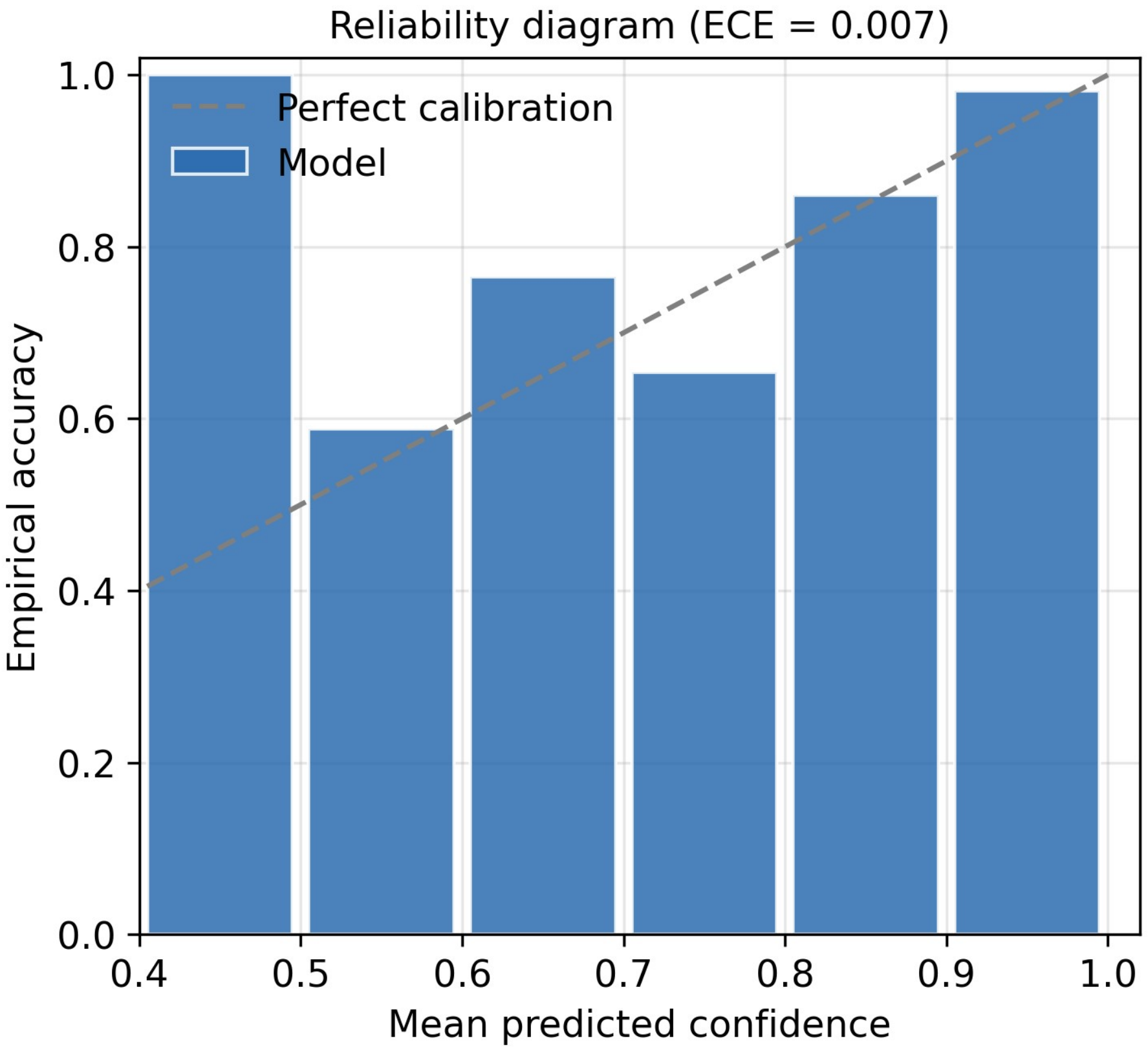

***Figure 4.*** *Reliability diagram of the proposed fine-tuned federated ConvNeXt-Tiny model on the test set. Bars close to the diagonal indicate well-calibrated confidence (expected calibration error 0.007).*

## 4.6 Federated robustness: cost of decentralization and effect of non-IID data

Two questions follow naturally from a federated design: how much accuracy, if any, does keeping data local cost relative to pooling it, and how does the framework behave when clients are *not* identically distributed? To answer both, we trained the same ConvNeXt-Tiny backbone three ways under one short, unified protocol so that the only variable was the data distribution—centralized, federated-IID, and federated non-IID with a Dirichlet($\alpha=0.5$) label skew. These are independent single-seed runs under a unified short protocol, so their figures differ slightly from the corresponding entries in Table 1 because of re-initialization and an independently drawn partition; the comparison of interest is within this controlled set, where only the client distribution changes. The outcome is summarized in Table 3 and Figure 5.

Two findings stand out and both are supported by McNemar's test on the per-image predictions. First, the IID federated model is statistically indistinguishable from the centralized model: 92.83% vs. 93.33% and the difference is not significant ($p=0.74$). If the clients are balanced, that is, if they do not have a significant difference in size, then distributing the data to five sites, and only exchanging model parameters, costs essentially nothing, and this is the empirical reason for a privacy-preserving design—the data can remain local with no measurable accuracy penalty. Second, when the partition is changed to a realistic non-IID partition, the accuracy drops significantly and dramatically from 92.83% to 84.00% ($p<0.001$ compared to the IID and the centralized model) and the $\kappa$ drops from 0.918 to 0.817 ($p<0.001$ compared to the IID and the centralized model). This reflects the widely observed sensitivity of Federated Averaging to client heterogeneity and reveals that the high IID numbers are not necessarily a sign of robustness to distribution shift. We thus do not consider the problem of heterogeneity-aware federated optimization to be solved, but rather as the key direction for future work.

***Table 3.*** *Controlled comparison of centralized training, federated learning with IID clients, and federated learning with non-IID (Dirichlet, $\alpha=0.5$) clients, using an identical ConvNeXt-Tiny backbone and protocol. Accuracy 95% CIs are from 2,000 bootstrap resamples.*

| Setting | Acc. (%) | Acc. 95% CI | F1 (%) | $\kappa$ | ECE |
| --- | --- | --- | --- | --- | --- |
| Centralized | 93.33 | [91.2, 95.2] | 93.31 | 0.924 | 0.022 |
| Federated (IID) | 92.83 | [90.7, 95.0] | 92.82 | 0.918 | 0.014 |
| Federated (non-IID) | 84.00 | [81.0, 86.8] | 82.13 | 0.817 | 0.063 |

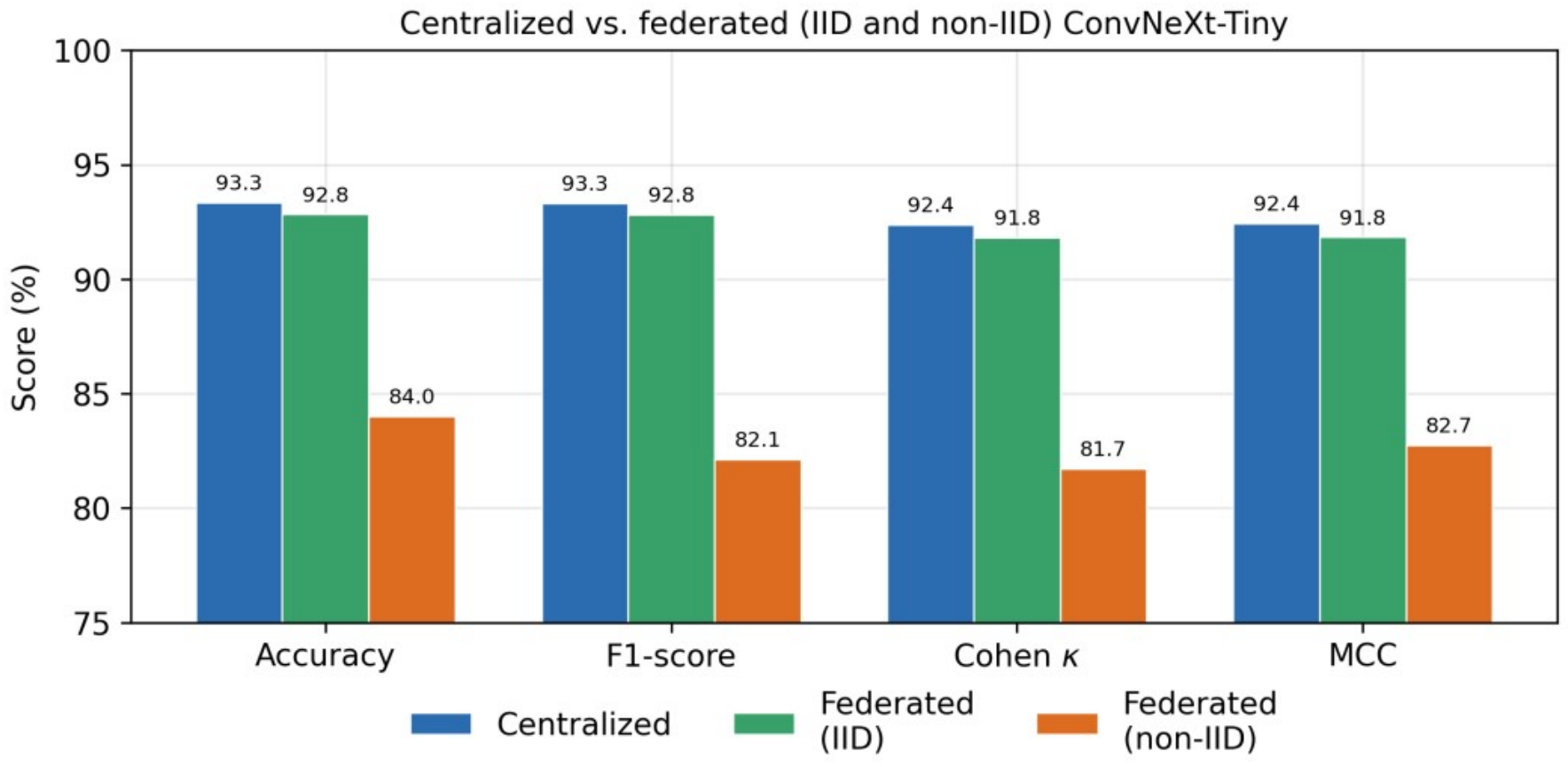

***Figure 5.*** *Centralized versus federated (IID and non-IID) ConvNeXt-Tiny on accuracy, F1, Cohen's $\kappa$, and MCC; the IID federated model matches centralized training while the non-IID partition causes a significant, quantified drop.*

## 4.7 Feature-space visualization

The feature space projections in Figure 6 provide a geometric representation of the model's learning. In both t-SNE and UMAP embeddings, most classes are grouped together in small, distinct clusters, suggesting discriminative features in the final layer. The only exception is always: normal-z-line and esophagitis samples bleed into each other. The smear in the embedding is not a random smear. It is located right at the point of the confusion matrix where it logs its errors and where per-class F1 dips for those two categories. The fact that the geometry and the errors align is actually a good thing because it means that the model is not failing on a shaky or noisy representation, but rather on a true visual similarity.

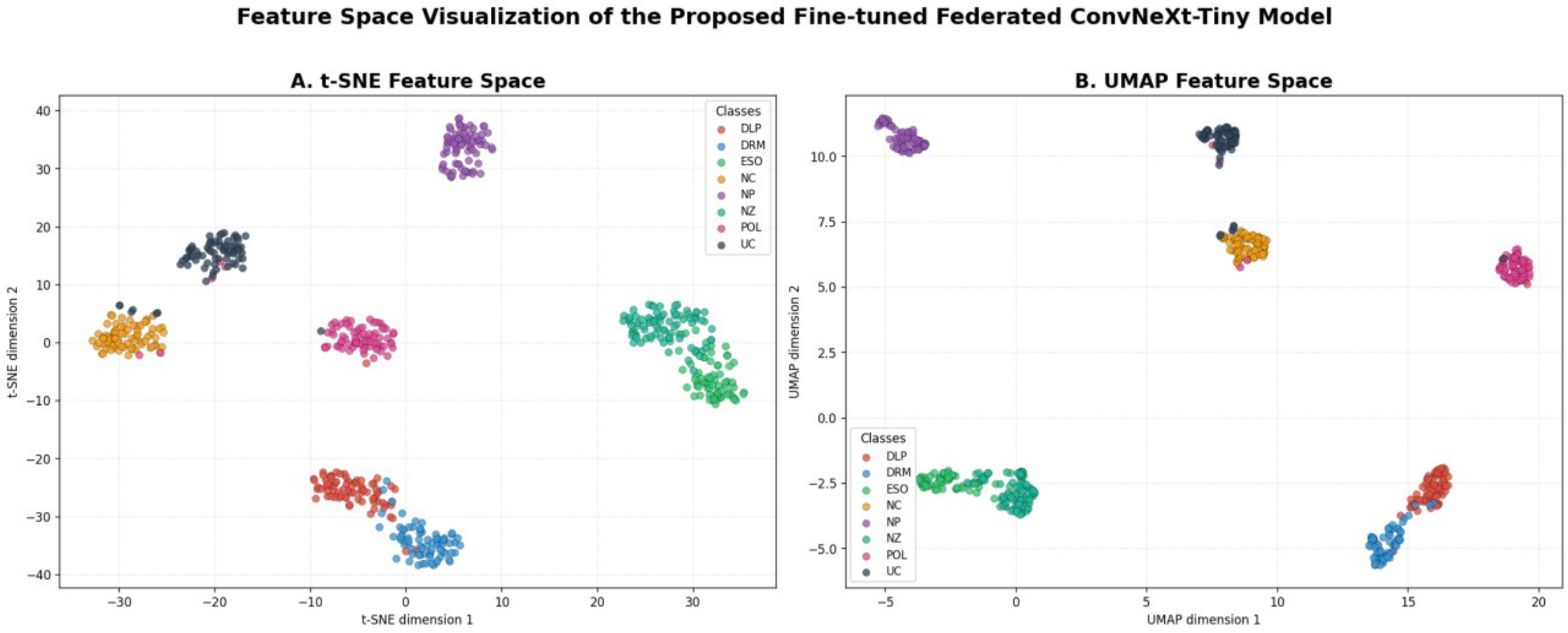

***Figure 6.*** *Feature-space visualization of the proposed model: (A) t-SNE and (B) UMAP projections of deep features from the test set, showing mostly compact, separable class clusters with a single consistent overlap between normal-z-line and esophagitis.*

## 4.8 Explainability

For the sake of the other decisions, a method called Grad-CAM, LIME and SHAP were used to look inside the decisions. The Grad-CAM maps in Figure 7 are promising: on predictions that are right, the heat is distributed over objects which are actually relevant to the clinical problem – polyp-like structures, inflamed mucosa, the margins of dye stained tissue, and an anatomical opening. If the model misclassified, the heat dispersed, falling on an uncertain mucosa, the edge of the frame or a stained patch, as one might predict when two classes share their visual cues. The LIME results in Figure S6 provide evidence at a superpixel level for the individual predictions, and the superpixels that are highlighted typically correspond to a mucosal boundary, polyp tissue, areas of inflammation, and characteristic anatomical structures. As SHAP maps in Figure S7 illustrate, the maps tend to be fuzzy, as they should, given the nature of pixel-based attribution in deep image models; however, the regions in the maps correspond to salient mucosal textures, lesion-like areas, and anatomic structures, and, in the misclassified normal-z-line example, SHAP identified the oesophageal opening and the surrounding mucosal texture that may help to explain the misclassification as esophagitis.

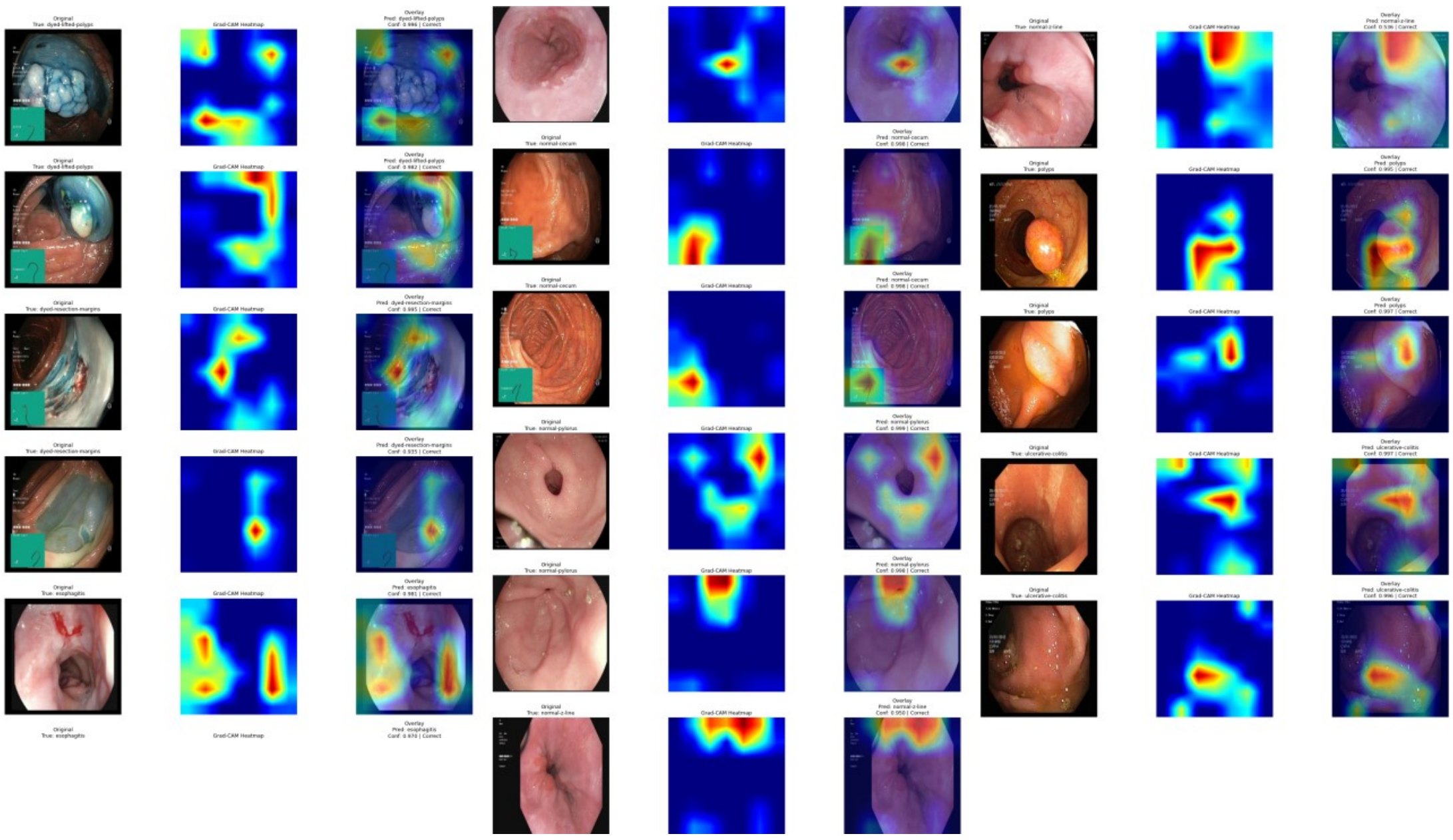

***Figure 7.*** *Grad-CAM visualization: each triplet shows an original frame, its Grad-CAM heatmap, and the overlay for the predicted class, with attention falling on clinically relevant tissue for correct predictions.*

The interpretability evidence from the three methods is summarized in Table S4 along with the feature-space view. The methods are complementary and mostly aligned: Grad-CAM provides global class-discriminative attention, LIME identifies local superpixels that contribute to a prediction, and SHAP provides estimates of the contributions of individual pixels and regions. They suggest that the model used visually meaningful GI regions to make predictions.

## 4.9 Comparison with previous work

Table 4 places this study against representative prior work on Kvasir-based GI classification and federated medical imaging. Earlier Kvasir studies reached strong accuracy but trained centrally and did not simulate a multi-client medical environment; federated surveys established the value of privacy-preserving collaboration but did not deliver an endoscopy-specific, interpretable, and statistically characterized framework. The present study combines privacy-preserving federation, a fair multi-backbone comparison, calibrated and significance-tested performance, an explicit non-IID robustness measurement, and multi-method explainability in a single pipeline.

*Table 4. Comparison with representative prior work on Kvasir-based gastrointestinal classification and federated medical imaging.*

| Study | Dataset | Method / model | Novelty relative to present study |
| --- | --- | --- | --- |
| Ahmed et al. (Ahmed et al. 2023) | Kvasir | Hybrid CNN with feature fusion | Centralized pipeline; no federated simulation or privacy preservation |
| Yoshioka et al. (Yoshioka et al. 2023) | Kvasir (z-line, esophagitis) | GoogLeNet/ResNet/MobileNet with Grad-CAM, SHAP | Binary task with XAI; no full eight-class federated framework |
| Gunasekaran et al. (Gunasekaran et al. 2023) | Kvasir-v2, eight classes | GIT-Net ensemble (DenseNet201, Inception, ResNet50) | Centralized ensemble; present study shows a single federated ConvNeXt-Tiny is |

| Study | Dataset | Method / model | Novelty relative to present study |
| --- | --- | --- | --- |
| | | | competitive |
| Guan et al. (Guan et al. 2024) | Multi-modality survey | Survey of federated learning in medical imaging | Review only; present study implements an endoscopy-specific federated framework |
| **Present study** | Combined Kvasir-v1/v2, 4,000 images, eight classes | FedAvg over five clients; ten models incl. fine-tuned ConvNeXt-Tiny; Grad-CAM/LIME/SHAP; non-IID robustness; calibration | Privacy-preserving, interpretable, calibrated, and heterogeneity-tested framework for eight-class GI classification |

## 5 Discussion and Limitation

Put together, it's a simple but powerful conclusion: An accurate, interpretable, well-calibrated GI endoscopy classifier can be trained without ever pooling images, but only when the clients are balanced. The fine-tuned federated ConvNeXt-Tiny achieved an accuracy of 94.17% and a macro ROC-AUC of 0.996 at an expected calibration error of 0.007, outperforming the other backbones by small but consistent margins, and keeping all the images on the client. The from-scratch custom CNN to 66% proves that the majority of this performance is from the pretrained backbone, and that a compact network cannot learn these 8 classes from a few thousand images.

The decentralization study is the heart of the paper, as it is the point where the limits of the method are made explicit and not hidden. The privacy claim is based on the empirical evidence that under IID clients the federated model is statistically indistinguishable from centralized training. A realistic non-IID partition, however, resulted in a drop of nearly nine points and—more significantly—the calibration error increased by more than quadrupling, meaning the degraded model not only made more errors, but did so with false confidence. The risky failure mode of a tool designed to assist, not supplant, a clinician: a well calibrated model identifies its own uncertain cases for human review, while an overconfident model does not. The interpretability analysis brings the rest of the picture: when the model is correct, it focuses on the true mucosal and lesion areas, and when it is wrong, it is on the visually ambiguous z-line/esophagitis boundary, where human readers also disagree.

There are two caveats. First, the federated environment was simulated from a single combined public dataset, even in the non-IID study, it does not capture the full device variation, label noise, and site-specific distribution shift of a real multi-institutional deployment. Second, patient-level information of sex or gender was not available with the endoscopic images in the publicly released Kvasir-v1 and Kvasir-v2 collections, and a sex- and gender-based analysis was not performed, nor was the generalizability of the reported results across sex and gender assessed.

# 6 Conclusion and Future Work

We showed that classification of gastrointestinal endoscopy can be reliably achieved on a combined dataset of eight classes, with the training process not involving the transfer of raw images from one client to another. Among all models tested, the proposed fine-tuned federated ConvNeXt-Tiny gave the best accuracy (94.17%), F1 (94.16%), macro ROC-AUC (0.996), Cohen's $\kappa$ (0.93), and expected calibration error (0.007). A controlled study revealed that the federated model performs as well as centralized training with IID clients, but not as well as centralized training with a realistic non-IID partition, where the calibration error deteriorates even more than the accuracy error; Grad-CAM, LIME and SHAP demonstrated that predictions are based on clinically relevant regions; t-SNE and UMAP demonstrated the class structure was largely separable. The overall picture is that of a classifier whose strengths and weaknesses are measured and not assumed. Future work will focus on directly addressing the heterogeneity gap via non-IID-aware federated optimization, larger patient-level multi-institutional cohorts, and clinical validation in a prospective study.

## Acknowledgments

None.

## Data Availability

The data will be available from the corresponding author upon request.

## Conflicts of Interest

The authors declare that there is no conflict of interest regarding the publication of this article.

## Funding

This research is fully funded by the Office of the Associate Provost for Research at United Arab Emirates University through its agreements with participating publishers for open-access publication.

## Ethics Statement

This study did not involve human participants, human tissue, or animals recruited by the authors.

## Supporting Information

Additional figures (Figures S1–S7) and tables (Tables S1–S4) are provided in the Supporting Information accompanying this article.

## References

Ahmed, I. A., E. M. Senan, T. H. Rassem, M. A. Ali, H. S. A. Shatnawi, S. M. Alwazer, and M. Alshahrani. 2023. “Hybrid Models for Endoscopy Image Analysis for Early Detection of Gastrointestinal Diseases Based on Fused Features.” *Diagnostics* 13: 1758. https://doi.org/10.3390/diagnostics13101758.

Alagappan, M., J. R. G. Brown, Y. Mori, and T. M. Berzin. 2018. “Artificial Intelligence in Gastrointestinal Endoscopy: The Future Is Almost Here.” *World Journal of Gastrointestinal Endoscopy* 10 (10): 239–49. https://doi.org/10.4253/wjge.v10.i10.239.

Ali, S. 2022. “Where Do We Stand in AI for Endoscopic Image Analysis? Deciphering Gaps and Future Directions.” *Npj Digital Medicine* 5: 184. https://doi.org/10.1038/s41746-022-00733-3.

Ali, S., M. Dmitrieva, N. Ghatwary, S. Bano, G. Polat, A. Temizel, et al. 2021. “Deep Learning for Detection and Segmentation of Artefact and Disease Instances in Gastrointestinal Endoscopy.” *Medical Image Analysis* 70: 102002. https://doi.org/10.1016/j.media.2021.102002.

Bernal, J., N. Tajkbaksh, F. J. Sánchez, B. J. Matuszewski, H. Chen, et al. 2017. “Comparative Validation of Polyp Detection Methods in Video Colonoscopy: Results from the MICCAI 2015 Endoscopic Vision Challenge.” *IEEE Transactions on Medical Imaging* 36: 1231–49. https://doi.org/10.1109/TMI.2017.2664042.

Borgli, H., V. Thambawita, P. H. Smedsrud, S. Hicks, D. Jha, et al. 2020. “HyperKvasir, a Comprehensive Multi-Class Image and Video Dataset for Gastrointestinal Endoscopy.” *Scientific Data* 7: 283. https://doi.org/10.1038/s41597-020-00622-y.

Brown, J. R. G., N. M. Mansour, P. Wang, M. A. Chuchuca, S. B. Minchenberg, M. Chandnani, et al. 2022. “Deep Learning Computer-Aided Polyp Detection Reduces Adenoma Miss Rate: A United States Multi-Center Randomized Tandem Colonoscopy Study.” *Clinical Gastroenterology and Hepatology* 20: 1499–1507.e4. https://doi.org/10.1016/j.cgh.2021.09.009.

Cao, Q., R. Deng, Y. Pan, R. Liu, Y. Chen, G. Gong, J. Zou, H. Yang, and D. Han. 2024. “Robotic Wireless Capsule Endoscopy: Recent Advances and Upcoming Technologies.” *Nature Communications* 15: 4597. https://doi.org/10.1038/s41467-024-49019-0.

Cohen, J. 1960. “A Coefficient of Agreement for Nominal Scales.” *Educational and Psychological Measurement* 20 (1): 37–46. https://doi.org/10.1177/001316446002000104.

Du, W., N. Rao, D. Liu, H. Jiang, C. Luo, Z. Li, T. Gan, and B. Zeng. 2019. “Review on the Applications of Deep Learning in the Analysis of Gastrointestinal Endoscopy Images.” *IEEE Access* 7: 142053–69. https://doi.org/10.1109/ACCESS.2019.2944676.

Efron, B., and R. J. Tibshirani. 1993. *An Introduction to the Bootstrap*. Chapman & Hall/CRC. https://doi.org/10.1201/9780429246593.

Guan, H., P. T. Yap, A. Bozoki, and M. Liu. 2024. “Federated Learning for Medical Image Analysis: A Survey.” *Pattern Recognition* 151: 110424. https://doi.org/10.1016/j.patcog.2024.110424.

Gunasekaran, H., K. Ramalakshmi, D. K. Swaminathan, J. Anitha, and M. Mazzara. 2023. “GIT-Net: An Ensemble Deep Learning-Based GI Tract Classification of Endoscopic Images.” *Bioengineering* 10: 809. https://doi.org/10.3390/bioengineering10070809.

Guo, C., G. Pleiss, Y. Sun, and K. Q. Weinberger. 2017. “On Calibration of Modern Neural Networks.” In *Proceedings of the 34th International Conference on Machine Learning (ICML)*, 70:1321–30.

He, K., X. Zhang, S. Ren, and J. Sun. 2016. “Deep Residual Learning for Image Recognition.” In *Proceedings of the IEEE Conference on Computer Vision and Pattern Recognition (CVPR)*, 770–78. https://doi.org/10.1109/CVPR.2016.90.

Hellmann, E. E., I. C. Ruppen, F. Dutra, A. C. Leandro, L. d. R. Piccoli, T. C. Barreto, A. M. S. Mendes, P. Barros, C. Zanini, and S. H. K. Lopes. 2025. “Importance of Early Diagnosis of Gastrointestinal Tumors: A Brief Review.” *Journal of Cancer Research Reviews & Reports*, 1–2. https://doi.org/10.47363/jcrr/2025(7)219.

Hsu, T. M. H., H. Qi, and M. Brown. 2019. “Measuring the Effects of Non-Identical Data Distribution for Federated Visual Classification.” arXiv preprint arXiv:1909.06335.

Huang, G., Z. Liu, L. van der Maaten, and K. Q. Weinberger. 2017. “Densely Connected Convolutional Networks.” In *Proceedings of the IEEE Conference on Computer Vision and Pattern Recognition (CVPR)*, 4700–4708. https://doi.org/10.1109/CVPR.2017.243.

Jha, D., S. Ali, S. A. Hicks, V. Thambawita, H. Borgli, P. H. Smedsrud, et al. 2021. “A Comprehensive Analysis of Classification Methods in Gastrointestinal Endoscopy Imaging.” *Medical Image Analysis* 70: 102007. https://doi.org/10.1016/j.media.2021.102007.

Jha, D., P. H. Smedsrud, M. A. Riegler, P. Halvorsen, T. de Lange, D. Johansen, and H. D. Johansen. 2020. “Kvasir-SEG: A Segmented Polyp Dataset.” In *MultiMedia Modeling. Lecture Notes in Computer Science*, 451–62. https://doi.org/10.1007/978-3-030-37734-2_37.

Larsen, S. L. V., Y. Mori, M. Dinis-Ribeiro, A. Repici, M. Misawa, R. Bisschops, et al. 2022. “Artificial Intelligence in Colonoscopy: A Review on the Current Status and Future Perspectives.” *DEN Open* 2: e109. https://doi.org/10.1002/deo2.109.

Liu, Z., Y. Lin, Y. Cao, H. Hu, Y. Wei, Z. Zhang, S. Lin, and B. Guo. 2021. “Swin Transformer: Hierarchical Vision Transformer Using Shifted Windows.” In *Proceedings of the IEEE/CVF International Conference on Computer Vision (ICCV)*, 10012–22. https://doi.org/10.1109/ICCV48922.2021.00986.

Liu, Z., H. Mao, C. Y. Wu, C. Feichtenhofer, T. Darrell, and S. Xie. 2022. “A ConvNet for the 2020s.” In *Proceedings of the IEEE/CVF Conference on Computer Vision and Pattern Recognition (CVPR)*, 11976–86. https://doi.org/10.1109/CVPR52688.2022.01167.

Lundberg, S. M., and S. I. Lee. 2017. “A Unified Approach to Interpreting Model Predictions.” In *Advances in Neural Information Processing Systems (NeurIPS)*. Vol. 30.

Maaten, L. van der, and G. Hinton. 2008. “Visualizing Data Using t-SNE.” *Journal of Machine Learning Research* 9: 2579–2605.

Mascarenhas, M. 2021. “Artificial Intelligence and Capsule Endoscopy: Unravelling the Future.” *Annals of Gastroenterology* 34: 300–309. https://doi.org/10.20524/aog.2021.0606.

Matthews, B. W. 1975. “Comparison of the Predicted and Observed Secondary Structure of T4 Phage Lysozyme.” *Biochimica Et Biophysica Acta (BBA) - Protein Structure* 405 (2): 442–51. https://doi.org/10.1016/0005-2795(75)90109-9.

McInnes, L., J. Healy, and J. Melville. 2018. “UMAP: Uniform Manifold Approximation and Projection for Dimension Reduction.” arXiv preprint arXiv:1802.03426.

McMahan, H. B., E. Moore, D. Ramage, S. Hampson, and B. Agüera y Arcas. 2017. “Communication-Efficient Learning of Deep Networks from Decentralized Data.” In *Proceedings of the 20th International Conference on Artificial Intelligence and Statistics (AISTATS)*, 1273–82.

McNemar, Q. 1947. “Note on the Sampling Error of the Difference Between Correlated Proportions or Percentages.” *Psychometrika* 12 (2): 153–57. https://doi.org/10.1007/BF02295996.

Min, J. K., M. S. Kwak, and J. M. Cha. 2019. “Overview of Deep Learning in Gastrointestinal Endoscopy.” *Gut and Liver* 13: 388–93. https://doi.org/10.5009/gnl18384.

Nazarian, S., B. Glover, H. Ashrafian, A. Darzi, and J. Teare. 2021. “Diagnostic Accuracy of Artificial Intelligence and Computer-Aided Diagnosis for the Detection and Characterization of Colorectal Polyps: Systematic Review and Meta-Analysis.” *Journal of Medical Internet Research* 23: e27370. https://doi.org/10.2196/27370.

Pang, X., Z. Zhao, and Y. Weng. 2021. “The Role and Impact of Deep Learning Methods in Computer-Aided Diagnosis Using Gastrointestinal Endoscopy.” *Diagnostics* 11: 694. https://doi.org/10.3390/diagnostics11040694.

Pogorelov, K., K. R. Randel, C. Griwodz, S. L. Eskeland, T. de Lange, D. Johansen, C. Spampinato, et al. 2017. “Kvasir: A Multi-Class Image Dataset for Computer Aided

Gastrointestinal Disease Detection.” In *Proceedings of the 8th ACM on Multimedia Systems Conference*, 164–69. https://doi.org/10.1145/3083187.3083212.

Ribeiro, M. T., S. Singh, and C. Guestrin. 2016. “‘Why Should i Trust You?’: Explaining the Predictions of Any Classifier.” In *Proceedings of the 22nd ACM SIGKDD International Conference on Knowledge Discovery and Data Mining*, 1135–44. https://doi.org/10.1145/2939672.2939778.

Săftoiu, A., C. Hassan, M. Areia, M. S. Bhutani, R. Bisschops, et al. 2020. “Role of Gastrointestinal Endoscopy in the Screening of Digestive Tract Cancers in Europe: ESGE Position Statement.” *Endoscopy* 52: 293–304. https://doi.org/10.1055/a-1104-5245.

Sandler, M., A. Howard, M. Zhu, A. Zhmoginov, and L. C. Chen. 2018. “MobileNetV2: Inverted Residuals and Linear Bottlenecks.” In *Proceedings of the IEEE Conference on Computer Vision and Pattern Recognition (CVPR)*, 4510–20. https://doi.org/10.1109/CVPR.2018.00474.

Selvaraju, R. R., M. Cogswell, A. Das, R. Vedantam, D. Parikh, and D. Batra. 2017. “Grad-CAM: Visual Explanations from Deep Networks via Gradient-Based Localization.” In *Proceedings of the IEEE International Conference on Computer Vision (ICCV)*, 618–26. https://doi.org/10.1109/ICCV.2017.74.

Stidham, R. W., W. Liu, S. Bishu, M. D. Rice, P. D. R. Higgins, J. Zhu, B. K. Nallamothu, and A. K. Waljee. 2019. “Performance of a Deep Learning Model Vs Human Reviewers in Grading Endoscopic Disease Severity of Patients with Ulcerative Colitis.” *JAMA Network Open* 2: e193963. https://doi.org/10.1001/jamanetworkopen.2019.3963.

Sumiyama, K., T. Futakuchi, S. Kamba, H. Matsui, and N. Tamai. 2020. “Artificial Intelligence in Endoscopy: Present and Future Perspectives.” *Digestive Endoscopy* 33: 218–30. https://doi.org/10.1111/den.13837.

Tan, M., and Q. V. Le. 2019. “EfficientNet: Rethinking Model Scaling for Convolutional Neural Networks.” In *Proceedings of the 36th International Conference on Machine Learning (ICML)*, 97:6105–14.

Teo, Z. L., L. Jin, A. F. Laine, J. S. Duncan, and M. Liu. 2024. “Federated Machine Learning in Healthcare: A Systematic Review on Clinical Applications and Technical Architecture.” *Npj Digital Medicine* 7: 60. https://doi.org/10.1038/s41746-024-01052-1.

Wadhwa, V., N. Patel, D. Grover, F. S. Ali, and N. Thosani. 2022. “Interventional Gastroenterology in Oncology.” *CA: A Cancer Journal for Clinicians* 73: 286–319. https://doi.org/10.3322/caac.21766.

Yoshioka, K., K. Tanioka, S. Hiwa, and T. Hiroyasu. 2023. “Deep-Learning Models in Medical Image Analysis: Detection of Esophagitis from the Kvasir Dataset.” arXiv preprint arXiv:2301.02390.